\documentclass[11pt]{article}

\usepackage[preprint]{requirements/acl}

\usepackage{times}
\usepackage{latexsym}
\usepackage[T1]{fontenc}
\usepackage[utf8]{inputenc}
\usepackage{microtype}
\usepackage{inconsolata}
\usepackage{graphicx}
\usepackage{algorithm}
\usepackage{algpseudocode}
\usepackage{multirow}
\usepackage{booktabs}
\usepackage{xspace}
\usepackage{lipsum}
\usepackage[most]{tcolorbox}
\usepackage{amsmath, amsfonts, amssymb}
\usepackage{tikz}
\usepackage{subcaption}

\usetikzlibrary{arrows.meta, positioning, shapes.misc}

\makeatletter
\newcommand{\repolink}{%
  \ifacl@anonymize
    \texttt{Code.zip} (supplementary)
  \else
    \href{https://github.com/espressoVi/SUTRA}{github.com/espressovi/SUTRA}%
  \fi
}
\makeatother

\newcommand{\passk}[1]{\ensuremath{\mathrm{pass}@#1}\xspace}
\definecolor{boxcol}{HTML}{DBECFF}
\definecolor{mathimp}{HTML}{344582}
\newcommand{\legendline}[2][black]{\raisebox{2pt}{\tikz{\draw[#1,#2, very thin](0,0) -- (5mm,0);}}}
\renewcommand{\paragraph}[1]{\par\noindent\textbf{#1}\hspace{1em}\xspace}
\newcommand{\parabull}[1]{\par\noindent$\diamond$ \textbf{#1}\hspace{1em}\xspace}

\title{{SUTRA}: Sound Upstream Trajectories Reinforce Accuracy}

\author{
  \textbf{Soumadeep Saha}, \textbf{Krish Sharma}, \textbf{Nicholas Asher} \\\\
  ANITI, Université de Toulouse\\
  \small{\textbf{Correspondence:} \href{mailto:soumadeep.saha97@gmail.com}{soumadeep.saha97@gmail.com}}
}

\begin{document}
\maketitle

\begin{abstract}
    Reinforcement Learning with Verifiable Rewards (RLVR) improves sampling
    efficiency, but how outcome supervision improves mathematical reasoning
    remains unclear. We investigate the hypothesis that RLVR works by
    reinforcing sound upstream reasoning---the prefix of a trajectory---through
    relaxed outcome verification, step-level error localization, and selective
    policy-loss masking. We find that: (i) relaxing verification to reward
    numerically approximate answers preserves exact-answer accuracy gains; (ii)
    errors in incorrect trajectories concentrate late, and RLVR substantially
    increases the rate of error-free prefixes and improves local step validity,
    even among correct outcome trajectories; and (iii) selectively masking the
    policy loss reveals a striking asymmetry: withholding supervision from the
    final quarter of a trajectory preserves RLVR's gains, whereas withholding it
    from the first quarter impairs learning. Surprisingly, prefix-masked training
    still yields highly error-free prefixes by stalling---repeating valid setup
    statements without advancing the derivation. Together, these findings show
    that outcome-based RLVR relies disproportionately on upstream-token
    supervision, and suggest that this supervision reinforces locally valid
    steps that advance a derivation.
\end{abstract}

\section{Introduction} \label{sec:intro} \footnote{Code: \repolink}
\emph{Reinforcement Learning with Verifiable Rewards} (RLVR)
\citep{shao2024deepseekmath, yu2026dapo} are primarily gains in sampling
efficiency \citep{yue2025does, saha2025kismath}---\passk{1} improves, while an
RLVR-trained large language model's (LLM's) ``reasoning capability boundary''
changes relatively little. This raises a central motivating question:
\textbf{How does outcome-based supervision improve sampling efficiency?}

We investigate a concrete explanation: RLVR improves sampling efficiency by
reinforcing \emph{sound upstream reasoning} \citep{samineni2025local,
saha2026bodhi}. In multi-step reasoning, a trajectory must satisfy a sequence of
local constraints---emitting code that compiles, taking permissible actions in
an agentic task \citep{MLSYS2025_5c20ca4b, saha2026bodhi}, or in mathematics,
preserving algebraic equality, drawing valid intermediate inferences, and
manipulating quantities consistently. Violating these constraints can derail an
otherwise viable solution strategy. Therefore, an LLM need not discover new
solution strategies to solve problems at a higher rate; it may simply execute
existing strategies more reliably.
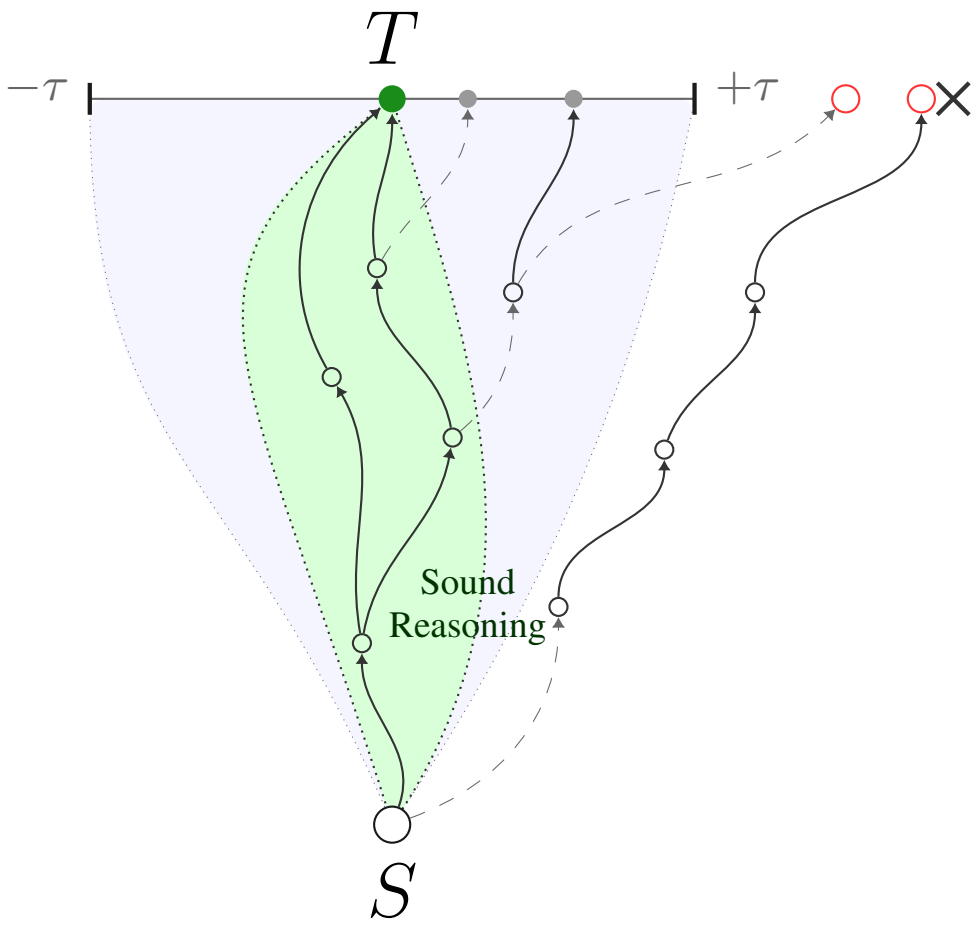
\begin{figure}[t]
    \centering
    \begin{tikzpicture}[
        x=1cm, y=0.8cm, >=Stealth,
        source node/.style={circle, draw=black!90, thin, inner sep=2.4pt, fill=white, label=below:{\Large $S$}},
        target node/.style={circle, fill=green!50!black!90, inner sep=1.8pt, label=above:{\Large $T$}},
        step node/.style={circle, draw=black!80, thin, inner sep=1.2pt},
        wrong node/.style={circle, draw=red!80, inner sep=1.8pt},
        end step node/.style={circle, fill=black!40, inner sep=1.2pt},
        cone line/.style={densely dotted, very thin, black!60},
        core line/.style={densely dotted, thin, black!80},
        slop line/.style={solid, thin, black!60},
        good path/.style={-{Latex[length=2pt,width=2.5pt]}, thin, black!80, smooth},
        bad path/.style={-{Latex[length=2pt,width=2.5pt]}, very thin, dashed, black!60, smooth},
        cross/.style={cross out, draw=black!80, thick, minimum size=6pt, inner sep=0pt, outer sep=0pt}
    ]

        \coordinate (S) at (0, 0);
        \coordinate (T) at (0, 6);
        \coordinate (SlopLeft) at (-2, 6);
        \coordinate (SlopRight) at (2, 6);

        \fill[blue!4, rounded corners=1mm] 
            (S) .. controls (-1, 3) and (-2, 3) .. (SlopLeft) 
            -- (SlopRight) 
            .. controls (1.7, 4) and (1.1, 2) .. (S);
        \draw[cone line] (S) .. controls (-1, 3) and (-2, 3) .. (SlopLeft);
        \draw[cone line] (S) .. controls (1.1, 2) and (1.7, 4) .. (SlopRight);

        \fill[green!15, rounded corners=1mm] 
            (S) .. controls (-1, 4) and (-1.6, 4.5) .. (T) 
            -- (T) 
            .. controls (0.5, 4) and (1.1, 2) .. (S);
        \draw[core line] (S) .. controls (-1, 4) and (-1.6, 4.5) .. (T);
        \draw[core line] (T) .. controls (0.5, 4) and (1.1, 2) .. (S);

        \draw[slop line] (SlopLeft) -- (SlopRight);
        \draw[thick, black!90] ([yshift=-3pt]SlopLeft) -- ([yshift=3pt]SlopLeft);
        \node[left, font=\footnotesize, text=black!60, yshift=2pt] at (SlopLeft) {$-\tau$};
        \draw[thick, black!90] ([yshift=-3pt]SlopRight) -- ([yshift=3pt]SlopRight);
        \node[right, font=\footnotesize, text=black!60, yshift=2pt] at (SlopRight) {$+\tau$};

        \node[source node] (Snode) at (S) {};
        \node[target node] (Tnode) at (T) {};

        \node[step node] (P1) at (-0.2, 1.5) {};
        \node[step node] (P2) at (0.4, 3.2) {};
        \node[step node] (P3) at (-0.1, 4.6) {};
        \node[step node] (P4) at (-0.4, 3.7) {};

        \node[step node] (W1) at (0.8, 4.4) {};
        \node[end step node] (WEnd) at (1.2, 6.0) {};
        \node[end step node] (WEnd2) at (0.5, 6.0) {};

        \node[step node] (B1) at (1.1, 1.8) {};
        \node[step node] (B2) at (1.8, 3.1) {};
        \node[step node] (B3) at (2.4, 4.4) {};
        \node[wrong node] (B4) at (3.5, 6.0) {};
        \node[cross, xshift = 6pt] at (B4) {};
        \node[wrong node] (B5) at (3.0, 6.0) {};


        \draw[good path] (Snode) to[out=70, in=270] (P1);
        \draw[good path] (P1) to[out=80, in=260] (P2);
        \draw[good path] (P2) to[out=100, in=270] (P3);
        \draw[good path] (P1) to[out=100, in=300] (P4);
        \draw[good path] (P4) to[out=120, in=220] (Tnode);
        \draw[good path] (P3) to[out=100, in=270] (Tnode);

        \draw[bad path] (P2) to[out=40, in=270] (W1);
        \draw[good path] (W1) to[out=90, in=270] (WEnd);
        \draw[bad path] (P3) to[out=60, in=270] (WEnd2);

        \draw[bad path] (Snode) to[out=20, in=270] (B1);
        \draw[good path] (B1) to[out=90, in=270] (B2);
        \draw[good path] (B2) to[out=70, in=270] (B3);
        \draw[good path] (B3) to[out=90, in=270] (B4);
        \draw[bad path] (W1) to[out=60, in=225] (B5);

        \node[font=\scriptsize, text=green!20!black, align=center] at (0.5, 1.8) {Sound\\Reasoning};
    \end{tikzpicture}

    \caption{
        \textbf{Exact solutions and near-misses can share ``good'' reasoning prefixes.}
        \emph{Dashed lines} (\legendline[black!60]{dashed}) represent erroneous
        transitions, and \emph{solid lines} (\legendline[black!60]{solid})
        represent valid transitions. An uncorrected early error can invalidate
        an entire subsequent derivation, whereas a late error leaves much of the
        preceding reasoning available for reinforcement.
    }
    \label{fig:diagram}
\end{figure}

Although outcome-based RLVR only evaluates the final answer, the resulting
``advantage'' signal is broadcast across the entire trajectory
\citep{shao2024deepseekmath}. As illustrated conceptually in
Fig.~\ref{fig:diagram}, an exact solution and a near-miss can share a sound
problem formulation and intermediate derivations before diverging, and crucially
both trajectories contain reasoning that would be useful to reinforce
\citep{liu-etal-2026-save}. The upstream trajectory (early prefix) is especially
consequential: it encodes problem formulation and strategy selection
\citep{sun2025begun} and constrains the subsequent derivation, so an uncorrected
upstream error can compromise a larger portion of the trace whereas a late error
leaves much of the preceding reasoning intact. If verifier-valid rollouts are
more likely to contain sound prefixes, final-answer rewards can implicitly
supervise upstream reasoning.

We decompose the key empirical and causal predictions of this mechanism into
three research questions: \textbf{RQ1:} How precisely must a verifier
distinguish exact answers from approximate ones to yield exact-answer accuracy
gains? \textbf{RQ2:} How does RLVR affect local step validity, and where along a
trajectory do reasoning errors occur? And \textbf{RQ3:} Does direct policy
supervision on upstream trajectories drive performance? Addressing these
questions reveals a cohesive picture of how outcome-based RLVR acts on reasoning
trajectories:

\parabull{Relaxing verifier precision preserves accuracy (\S\ref{sec:weak-superv})}
If near-misses retain sound prefixes, rewarding them alongside exact solutions
may preserve much of the useful learning signal. Relaxing the verifier to admit
numerically close answers (clipped $\ell_1$ tolerance admitting $\sim25\%$ error;
\S\ref{sec:training}), consistent with Fig.~\ref{fig:diagram}, we find that
exact-answer accuracy shows no statistically significant degradation relative to
standard RLVR across AIME25, AIME26, and MATH500, and the predicted error
distribution does not shift toward the approximate reward window.

\parabull{RLVR improves local validity, while errors in wrong traces concentrate late (\S\ref{sec:trace-validity}--\ref{sec:localizing})}
Restricting to trajectories that reach the exact answer, RLVR increases the
fraction of locally valid steps on MATH500 by $9.4$pp over a distilled baseline%
---with comparable gains under relaxed verification---and substantially
increases the rate of error-free prefixes on AIME. In incorrect trajectories
from RLVR-trained models, non-terminal errors concentrate toward the end of the
trace rather than the prefix.

\parabull{Withholding upstream supervision hurts performance significantly (\S\ref{sec:pref-interv}--\ref{sec:discussion})}
Masking the policy loss on either the first or final $25\%$ of each trajectory
reveals a stark asymmetry: withholding gradients from the final quarter
(including the final answer) preserves RLVR's accuracy and local-validity gains,
whereas withholding prefix-token supervision from the first quarter eliminates
roughly two-thirds of the MATH500 gain and drops AIME accuracy below the
distilled initialization.

Analyzing the prefix-masked policy's failure mode refines the picture further
(\S\ref{sec:discussion}): on AIME, the prefix-masked checkpoint achieves a
\emph{higher} error-free prefix rate than standard RLVR ($91\%$ vs.\ $81\%$)
while solving almost no problems, because it avoids local errors by stalling---%
repeatedly restating objectives and valid setup steps without advancing the
derivation. Together, these findings show that RLVR relies disproportionately on
upstream-token supervision. They suggest that such supervision reinforces not
just locally valid reasoning, but reasoning that \emph{advances a derivation}.

\section{Background}
\label{sec:background}

\par\noindent\textbf{RLVR} \citep{lambert2025tulu3} refers to a family of
policy-gradient algorithms that use reward signals from symbolic or programmatic
verifiers to improve LLM performance on reasoning tasks. Popular RLVR
algorithms, such as GRPO \citep{shao2024deepseekmath}, DAPO \citep{yu2026dapo},
or Dr.~GRPO \citep{drgrpo}, do not evaluate intermediate steps in a rollout;
instead they rely on final-outcome correctness across a group of $G$ sampled
rollouts $\{o_i\}_{i=1}^G$ to estimate policy gradients. Omitting the KL penalty
\citep{drgrpo, yu2026dapo, hu2025openreasonerzero}, the GRPO objective is:
\begin{equation}
\footnotesize
\begin{split}
    &\mathcal{J}_{\text{GRPO}}(\theta) = \frac{1}{G}\sum_{i=1}^G \frac{1}{|o_i|} \sum_{t=1}^{|o_i|} \min \Big( r_{\theta}(o_{i,t} \mid q, o_{i,<t}) \textcolor{red}{\hat{A}_{i}}, \\
    &\quad\operatorname{clip}\!\left(r_{\theta}(o_{i,t} \mid q, o_{i,<t}), 1 - \epsilon_{\text{low}}, 1 + \epsilon_{\text{high}}\right) \textcolor{red}{\hat{A}_{i}} \Big),
\end{split}
\label{eq:GRPO-obj}
\end{equation}
where $r_{\theta}(o_{i,t} \mid q, o_{i,<t}) = \frac{\pi_{\theta}(o_{i,t} \mid q, o_{i,<t})}{\pi_{\theta_{\text{old}}}(o_{i,t} \mid q, o_{i,<t})}$
is the token-level importance ratio, and
$\hat{A}_{i} = \frac{\mathcal{R}_i - \bar{\mathcal{R}}}{\sigma_{\mathcal{R}}}$
is the group-normalized advantage of the $i$-th rollout with outcome rewards
$\mathcal{R}_1, \ldots, \mathcal{R}_G$, mean $\bar{\mathcal{R}}$, and standard
deviation $\sigma_{\mathcal{R}}$.  Crucially, the outcome-derived advantage
$\hat{A}_i$ is broadcast uniformly across all tokens, even if some subsequences
of tokens in the rollout constitute erroneous reasoning.

\paragraph{Sampling efficiency and exploration collapse.} While RLVR
unequivocally improves \passk{1} accuracy, there is broad consensus that it
primarily improves sampling efficiency rather than expanding on the base model's
reasoning capability boundary. RL-trained policies exhibit degraded
\passk{k}-scaling \citep{yue2025does}, remain constrained by the base support
\citep{wu2025invisible}, and compress trajectory coverage relative to supervised
fine-tuning \citep{matsutani2026rl}. Mechanistically, this exploration collapse
reflects rapid policy-entropy decay driven by the covariance between token
log-probabilities and policy updates \citep{cui2025entropy}, and is tied to a
small minority of high-entropy ``forking'' or structurally critical decision
tokens \citep{wang2025beyond, cheng2025reasoningexp, jang-etal-2026-bad}.
Consistent with this view, \citet{saha2025kismath} link lower-entropy
over-confidence in RLVR models to degraded generalization at larger $k$, and
\citet{saha2026bodhi} show that this collapse is semantic rather than merely
stylistic. Together, these findings highlight our key motivating question:
\emph{if RLVR does not ``teach problem solving'', how does outcome-only
supervision improve sampling efficiency?}

\paragraph{Local trace validity and process supervision.} Explicit intermediate
supervision via process reward models (PRMs) improves step-level reliability
\citep{math500, cui2025prime}, yet recent work suggests that outcome-only RLVR
may implicitly achieve a similar effect by reinforcing locally valid reasoning
\citep{samineni2025local, wen2026reinforcement, saha2026bodhi}.
\citet{samineni2025local} provide preliminary evidence that RL post-training
improves local trace coherence, while \citet{wen2026reinforcement} introduce
CoT-\passk{k} (requiring both intermediate and final correctness) to argue that
``\emph{RLVR implicitly incentivizes correct reasoning in base LLMs}.'' However,
their mathematical reasoning results are mixed, leading them to suggest that a
``\emph{distilled LLM may already master major reasoning capabilities that can
be learned with RLVR}''---underscoring the need to isolate RLVR's effect on
trace validity. \citet{saha2026bodhi} similarly observe higher local validity on
a noise-free maze proxy, conjecturing that RLVR improves sampling efficiency by
learning local constraints. Our work tests the empirical and causal predictions
of this hypothesis.

\paragraph{Spurious and noisy rewards.} A parallel line of work shows that
strict exact-answer verification is not necessary for RLVR gains.
\citet{shao2026spurious} demonstrate that even spurious or randomized rewards
can improve sampling efficiency, \citet{agarwal2025unreasonable} show that pure
entropy minimization without verification resurfaces latent capabilities, and
\citet{chen2026exploration} attribute such gains to clipping-induced
exploitation dynamics. Relatedly, \citet{zhu2025surprising} show that negative
trajectories themselves carry substantial learning signal, while
\citet{plesner2026imperfect} examine RLVR robustness under varying granularities
of label corruption in coding tasks, finding that imperfect verification can
still support successful RLVR training. Rather than injecting unstructured label
corruption, we apply a \emph{structured}, clipped $\ell_1$-tolerance relaxation
on numerical math answers (\S\ref{sec:training}), and use it as a diagnostic
probe to study how outcome supervision shapes intermediate reasoning steps.

\paragraph{Prefix structure and credit assignment.} Since RLVR typically
broadcasts $\hat{A}_i$ across all tokens, recent work has examined where in a
trajectory RLVR updates actually concentrate and how to improve token-level
credit assignment \citep{meng2026sparse, li2026outcome}.
\citet{bogdan2025thought} show that early planning and setup steps act as
``thought anchors'' governing downstream outcomes, and \citet{zhou2026locked}
demonstrate that RLVR likelihood shifts are an order of magnitude larger before
the first mathematical operation, narrowing solution breadth at the trace prefix.
\citet{sun2025begun} exploit the observation that early reasoning strongly
predicts final-answer success to design a prefix-based optimization algorithm
that improves RLVR performance. Whereas \citet{sun2025begun, sang2026tokens}
leverage prefix informativeness as an optimization tool and
\citet{zhou2026locked} characterize where diversity narrows, we directly
intervene on which trajectory positions contribute to the policy loss while
holding rollout generation and verification fixed. Combining this intervention
with relaxed verification and step-level error localization reveals a pronounced
prefix--suffix asymmetry and exposes an error-free stalling failure mode that
distinguishes local validity from derivational progress.

\section{Methodology}
\label{sec:method}

\paragraph{Notation.} Throughout, we denote model checkpoints in
\texttt{typewriter} (e.g., \texttt{distilled}, \texttt{exact}, \texttt{close},
\texttt{far}) or by their full names (e.g., RLVR (Far)), and trace-outcome
categories in \textsc{small caps} (\textsc{exact}, \textsc{near-miss},
\textsc{far}).

\subsection{Training and Evaluation}
\label{sec:training}

\paragraph{Training.} Starting from \texttt{Qwen3-8B-Base} \citep{qwen3}, we
apply LongCoT distillation \citep{deepseekr1} on \texttt{OpenThoughts-114k}
\citep{guha2025openthoughts} to obtain our initialization checkpoint
\texttt{distilled}, and then run RLVR training on \texttt{DAPO-math-17k}
\citep{yu2026dapo} under two outcome-reward regimes:
\par\noindent\textbf{Exact rewards:} (\texttt{exact})$\quad$ $+1$ if the
predicted answer $\hat{y}$ matches the ground truth $y$, and $-1$ otherwise.
\par\noindent\textbf{Relaxed rewards:}$\quad$ A clipped tolerance-based reward
governed by threshold $\tau = \max\big(a,\, \min(\gamma\cdot y,\, b)\big)$,
awarding $+1.0$ if $|y - \hat{y}| \le \tau$ and $-1.0$ otherwise. $a$ and $b$
clip the tolerance floor and ceiling and $\gamma \in (0, 1]$ scales the allowed
relative deviation of the prediction $\hat{y}$ from the ground truth $y$.

We train two relaxed-reward checkpoints: \texttt{far} with
$(a, b, \gamma) = (5, 99, 25\%)$ and \texttt{close} with $(2, 9, 5\%)$. All RLVR
runs additionally include an identical format reward ($\pm 0.5$) for emitting
the expected reasoning and answer delimiters. Each RL run takes $\sim400$
GPU-hours on $16\times$ H100 GPUs, and uses the Dr.~GRPO \citep{drgrpo}
objective, which removes the $|o_i|^{-1}$ and $\sigma_{\mathcal{R}}$ normalizers
to avoid length and difficulty biases (Eq.~\ref{eq:GRPO-obj}).

Because \texttt{DAPO-math-17k} answers are integers ($\sim86\%$ under three
digits), clipping prevents empty near-miss windows for small targets ($|y| < 20$
under \texttt{close}, $\sim40\%$ of examples) and overly permissive windows for
large targets under \texttt{far}. Relaxing verification substantially alters the
training signal: the fraction of positively rewarded trajectories rises from
$46.35\%$ (\texttt{exact}) to $54.88\%$ (\texttt{close}) and $63.86\%$
(\texttt{far}), and these differences persist throughout training
(Fig.~\ref{fig:training-curves}). Further training details and hyperparameters
are in Appendix~\ref{sec:appendix-expdet}.

\paragraph{Evaluation Datasets.} We evaluate on the MATH500 \citep{math500},
AIME2025 \citep{aime25}, and AIME2026 \citep{aime26} datasets. Not all
ground-truth answers in MATH500 can be interpreted as real numbers; we remove
questions whose reference answers contain text, matrices, unbound variables, or
geometric entities, as well as questions with answer $0$, leaving $410$
questions with non-zero floating-point ground-truth answers. Each AIME set has
$30$ questions with integer answers, and we use the combined set of all $60$
AIME2025 and AIME2026 questions---referred to as AIME2025/26---in some analyses.

Unless stated otherwise, inference uses default sampling parameters ($T=1.0$,
\texttt{max\_tokens}$=4096$). We report question-level bootstrapped $95\%$
confidence intervals (CIs) in square brackets, and specify the number of
rollouts alongside each experiment. 

\subsection{Localizing Errors in Traces}
\label{sec:judge}

To evaluate step-level reasoning, we prompt \texttt{gemma-4-26B-A4B}
\citep{gemma4} zero-shot with the problem statement, the ground-truth answer,
all preceding steps, and the target step, taking the majority vote with three
samples ($T=0.6$, \texttt{top\_p}$=0.95$, \citealp{selfconsistency}).
Operationally, we define \emph{local validity} as the absence of a detected
mathematical, algebraic, or logical error in a segmented step; following our
judging prompt (Fig.~\ref{fig:judge_prompt}), benign planning, problem
restatements, and mathematically harmless backtracking are marked valid. Local
validity therefore measures error avoidance as opposed to utility---a
distinction that is central in \S\ref{sec:discussion}.

The judge was validated with identical settings on the \texttt{MATH} split of
\texttt{ProcessBench} \citep{processbench} ($1$K problems with step-level
annotations), where it outperforms both dedicated PRMs and other frontier LLMs
on error detection ($85.2\%$) and correct-trace identification ($95.1\%$),
achieving an F1 of $89.9\%$ (Table~\ref{tab:judge-val}; details and an
independent \texttt{Qwen3.8-27B} judge ablation are in
Appendix~\ref{sec:appendix-judge}).

We bin traces by relative error $\delta = \tfrac{|\hat{y} - y|}{|y|}$ into
\textsc{exact} ($\delta=0$), \textsc{near-miss} ($0 < \delta \leq 5\%$), and
\textsc{far} ($\delta > 5\%$) traces. Because \textsc{near-miss} and
\textsc{far} traces declare an incorrect answer, they trivially contain an error
in the terminal step; \textbf{this trivial error is excluded} from all analyses.

\section{Results}
\label{sec:results}

\begin{table*}[t]
    \centering
    \footnotesize
    \setlength{\tabcolsep}{4.5pt}
    \renewcommand{\arraystretch}{0.95}
    \begin{tabular}{l|rrr}
        \toprule
        \textbf{Checkpoint}     & \textbf{AIME25} (30) & \textbf{AIME26} (30) & \textbf{MATH500} (410) \\
        \midrule
        Distilled      & $\mathbf{5.00}\,[1.67, 8.75]$   & $\mathbf{5.42}\,[0.00, 12.08]$  & $\mathbf{54.97}\,[51.83, 58.08]$ \\
        RLVR (Exact)   & $\mathbf{20.00}\,[8.75, 32.92]$ & $\mathbf{16.25}\,[7.08, 26.67]$ & $\mathbf{85.88}\,[83.14, 88.51]$ \\
        RLVR (Close)   & $\mathbf{19.58}\,[7.92, 32.92]$ & $\mathbf{18.75}\,[7.92, 31.25]$ & $\mathbf{85.15}\,[82.20, 88.02]$ \\
        RLVR (Far)     & $\mathbf{21.67}\,[9.17, 35.43]$ & $\mathbf{15.83}\,[6.25, 27.08]$ & $\mathbf{86.92}\,[84.18, 89.51]$ \\
        \midrule
        $\Delta$Close  & $\mathbf{-0.42}\,[-5.42, +5.00]\;(p{=}0.93)$ & $\mathbf{+2.50}\,[-2.08, +7.92]\;(p{=}0.36)$ & $\mathbf{-0.73}\,[-2.20, +0.76]\;(p{=}0.34)$ \\
        $\Delta$Far    & $\mathbf{+1.67}\,[-1.67, +5.42]\;(p{=}0.43)$ & $\mathbf{-0.42}\,[-4.17, +4.17]\;(p{=}0.92)$ & $\mathbf{+1.04}\,[-0.40, +2.47]\;(p{=}0.16)$ \\
        \bottomrule
    \end{tabular}
    \caption{
        \textbf{Performance with relaxed supervision.} RLVR training with
        rewards for approximate answers produces no statistically significant
        degradation in exact accuracy. We report \passk{1}-accuracy (\%,
        $\mathrm{avg}@8$) with question-level 95\% bootstrap CIs, alongside
        paired bootstrap differences ($\Delta$, two-sided $p$-values) relative
        to RLVR (Exact).
    }
    \label{tab:perf}
\end{table*}

\subsection{Performance with Relaxed Supervision}
\label{sec:weak-superv}

We first address \textbf{RQ1} by testing how precisely an outcome verifier must
discriminate between exact and approximate answers (\S\ref{sec:training}). As
shown in Table~\ref{tab:perf}, all three RL-trained checkpoints substantially
outperform \texttt{distilled} across all three benchmarks. Surprisingly,
relaxing the verifier produces no statistically significant degradation in
exact-answer accuracy relative to \texttt{exact}---with paired differences on
MATH500 tightly bounded within $\pm 2.5$pp ($85.15\%$--$86.92\%$ vs.\ $54.97\%$
for \texttt{distilled}; wider CIs on the $30$-question AIME sets)---despite the
large shift in positive reward frequency (\S\ref{sec:training}).

\begin{figure*}[t!]
    \centering
    \includegraphics[width=\textwidth]{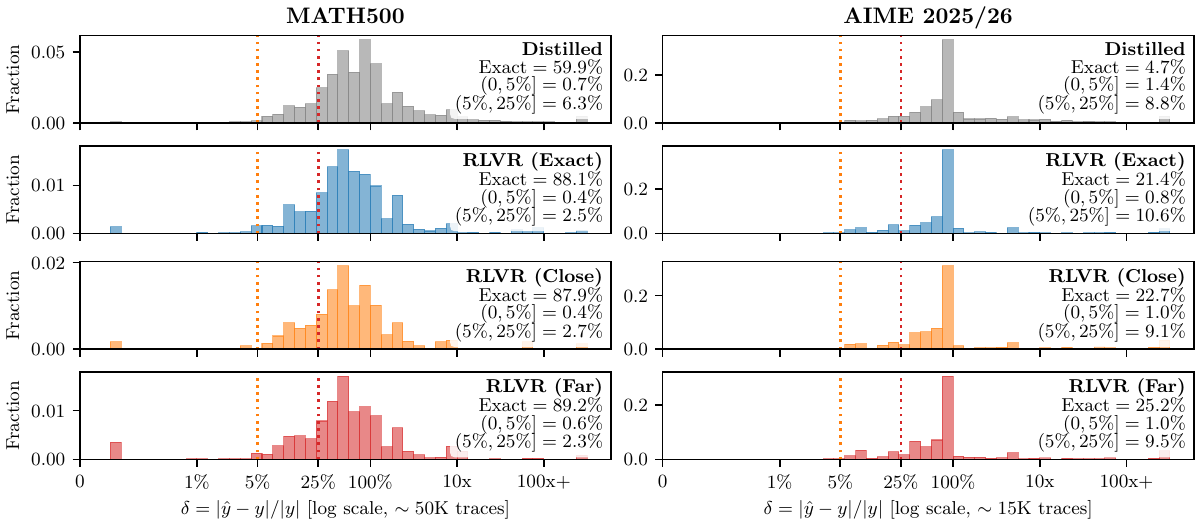}
    \caption{
        \textbf{Distribution of final-answer relative errors under different
        training regimes.} Histograms aggregate all parseable numerical answers
        across $128$ MATH500 ($256$ AIME2025/26) rollouts per problem, excluding
        truncated or unparseable traces (accounting for slight accuracy
        differences from Table~\ref{tab:perf}). There is no appreciable shift
        toward the rewarded tolerance windows.
    }
    \label{fig:error-dist}
\end{figure*}

\paragraph{Do relaxed rewards encourage approximate answers?} Since the relaxed
verifier rewards exact and non-exact predictions within the tolerance window
identically, it might be expected to shift the policy toward generating
approximate answers. Sampling $128$ responses per MATH500 problem ($256$ per
AIME problem), Fig.~\ref{fig:error-dist} shows that the relative-error
distributions ($\delta = |\hat{y}-y|/|y|$) remain virtually identical across
\texttt{exact}, \texttt{close}, and \texttt{far}, with no accumulation in the
$(0,5\%]$ or $(5\%,25\%]$ intervals.

These findings show that precise discrimination between exact answers and near
misses is not essential for substantial RLVR gains. Importantly, while relaxed
verification still rewards exact solutions and broadly separates plausible from
far-off answers, it does not induce ``reward hacking'' into the approximate
window. To understand how the rewards shape the reasoning itself, we next
examine the traces.

\subsection{How Does RLVR Change Reasoning?}
\label{sec:trace-validity}

To address the first half of \textbf{RQ2}, we test whether RLVR improves local
step validity, and whether this effect persists under relaxed verification. To
separate improvements in reasoning quality from higher final-answer accuracy,
which could mechanically raise validity, we restrict our comparison to
trajectories that reach the exact ground-truth answer. Using our step-level
judge (\S\ref{sec:judge}), we compute \emph{trace validity} as the fraction of
locally valid non-terminal steps in a trajectory.

\paragraph{RLVR improves local reasoning validity.} On MATH500, \texttt{exact},
\texttt{close}, and \texttt{far} improve trace validity over \texttt{distilled}
by $+9.4$pp, $+9.4$pp, and $+8.9$pp, respectively (all $p \le 0.004$;
Table~\ref{tab:validity-improv}). On AIME2025/26, \texttt{close} ($+5.2$pp,
$p=0.014$) and \texttt{far} ($+7.4$pp, $p=0.020$) likewise achieve significant
gains, while \texttt{exact} shows a comparable positive trend ($+4.9$pp,
$p=0.128$) with wider intervals due to the smaller number of paired questions.
Even among final-answer correct traces (\textsc{exact}), RLVR yields more
locally valid reasoning, and this improvement persists without exact-answer
discrimination.

\begin{table}[htbp]
    \centering
    \footnotesize{\begin{tabular}{l|ccc}
        \toprule
        Checkpoint      & $\Delta$ (pp) & 95\% CI & $p$-value \\
        \midrule
                        & \multicolumn{3}{c}{\textbf{MATH500}}\\
        \midrule
        RLVR (Exact)    & $+9.4$ & $[+4.2, +15.7]$ & $0.002$ \\
        RLVR (Close)    & $+9.4$ & $[+3.7, +16.3]$ & $0.004$ \\
        RLVR (Far)      & $+8.9$ & $[+4.1, +14.5]$ & $0.002$ \\
        \midrule
                        & \multicolumn{3}{c}{\textbf{AIME2025/26}}\\
        \midrule
        RLVR (Exact)   & $+4.9$ & $[-1.9, +13.6]$  & $0.128$ \\
        RLVR (Close)   & $+5.2$ & $[+1.2, +9.8]$   & $0.014$ \\
        RLVR (Far)     & $+7.4$ & $[+1.0, +14.4]$  & $0.020$ \\
        \bottomrule
    \end{tabular}}
    \caption{
        \textbf{RLVR improves local trace validity even with relaxed verification.}
        Paired question-level bootstrapped differences on \textsc{exact}
        trajectories relative to the \texttt{distilled} checkpoint.
    }
\label{tab:validity-improv}
\end{table}

\subsection{Where Are the Errors?}
\label{sec:localizing}

\begin{figure*}[t!]
    \centering
    \begin{subfigure}{.48\textwidth}
        \centering
        \includegraphics[width=\linewidth]{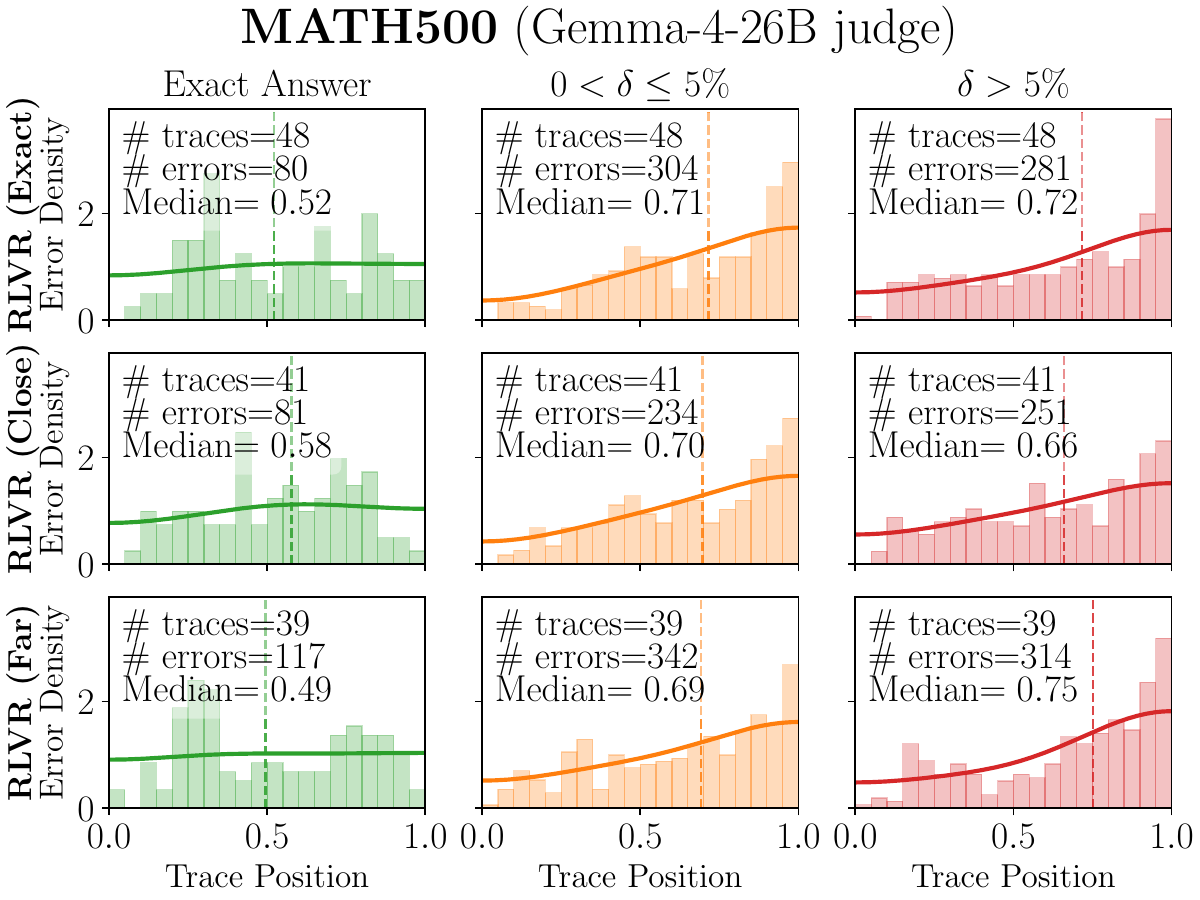}
    \end{subfigure}
    \begin{subfigure}{.48\textwidth}
        \centering
        \includegraphics[width=\linewidth]{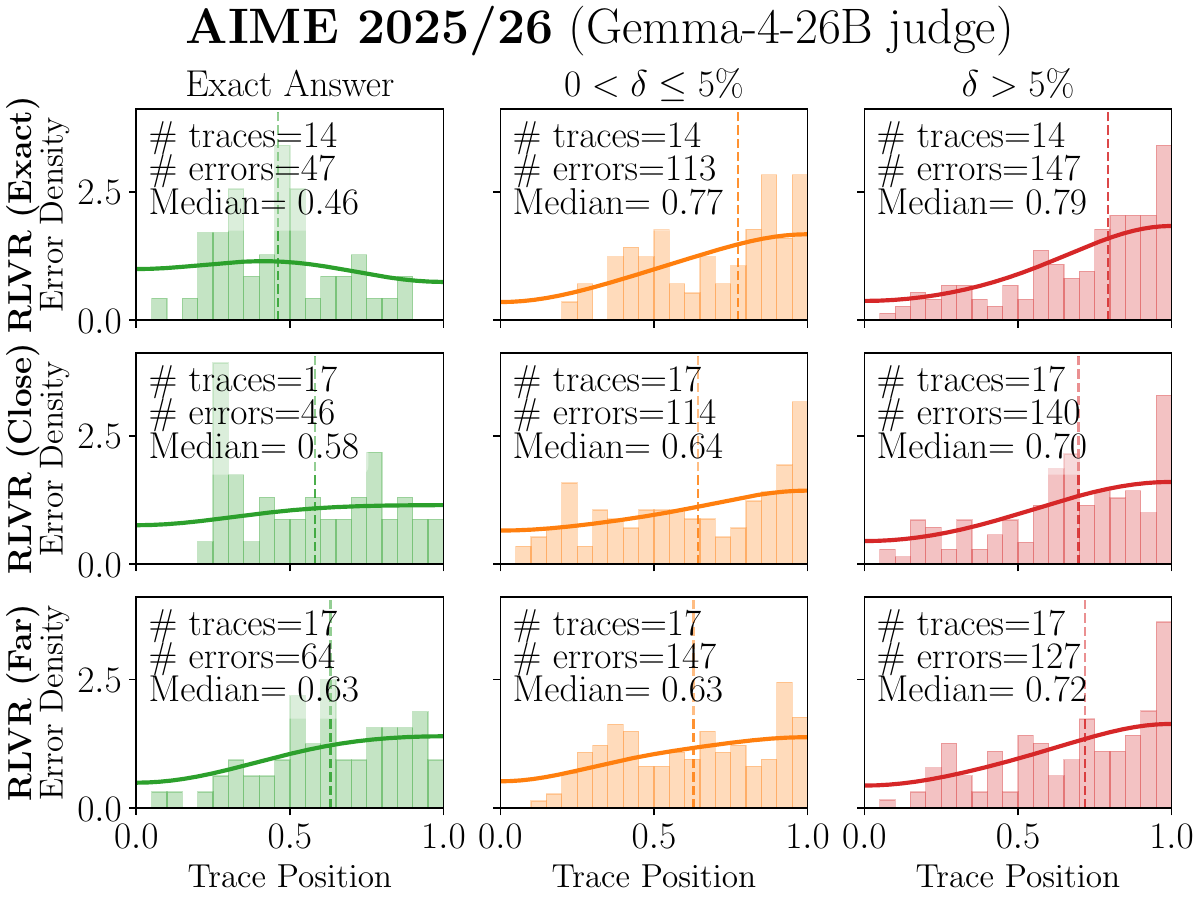}
    \end{subfigure}
    \caption{
        \textbf{Spatial error density across reasoning traces.}
        In both \textsc{near-miss} ($0 < \delta \le 5\%$) and \textsc{far}
        ($\delta > 5\%$) trajectories, reasoning errors are concentrated towards
        the end of the trace.
    }
    \label{fig:error-density}
\end{figure*}

Fig.~\ref{fig:diagram} suggests that relaxed verification preserves
local-validity gains because even incorrect trajectories share sound upstream
prefixes before diverging. To test the second half of \textbf{RQ2}, we localize
errors using stratified sampling (Appendix~\ref{sec:appendix-judge}): for every
question that admits at least one \textsc{exact}, \textsc{near-miss}, and
\textsc{far} rollout out of $128$ samples, we randomly draw one trajectory per
category and evaluate its steps with our judge (\S\ref{sec:judge}). This paired
design controls for question difficulty within each checkpoint; because each
checkpoint's eligible subset depends on its own outcome profile and only
partially overlaps across checkpoints, we verify that a qualitatively similar
pattern holds under on-policy (unconditional/natural) sampling on the full
AIME2025/26 set (Appendix~\ref{sec:appendix-extra}, Fig.~\ref{fig:natural-error-density}).

Fig.~\ref{fig:error-density} reveals a clear spatial separation in RLVR-trained
models: non-terminal errors in \textsc{exact} traces are spread roughly
uniformly, whereas errors in both \textsc{near-miss} ($0 < \delta \le 5\%$) and
\textsc{far} ($\delta > 5\%$) traces concentrate toward the end of the rollout.
Notably, this separation between correct and incorrect trajectories is less
pronounced under \texttt{distilled} (Fig.~\ref{fig:prefix-error-density}).
Across \texttt{exact}, \texttt{close}, and \texttt{far}, errors in
\textsc{near-miss} traces occur later than in \textsc{exact} traces, reaching
statistical significance in five of six comparisons: the mean error position
shifts by $+0.14\,(p=0.001)$, $+0.14\,(p=0.003)$, and $+0.08\,(p=0.076)$ on
MATH500, and by $+0.19\,(p=0.001)$, $+0.23\,(p=0.010)$, and $+0.20\,(p<0.001)$ on AIME.%
\footnote{Full CIs are in Table~\ref{tab:err-later}, Appendix~\ref{sec:appendix-extra}.}

Because spatial densities normalize over all detected errors, we also measure
the unconditional rate of completely error-free prefixes. With on-policy
sampling on AIME ($3$ rollouts per question, $N=180$), the probability that the
first $25\%$ of a trajectory contains zero detected errors rises from
$0.58\,[0.51, 0.66]$ under \texttt{distilled} to $0.81\,[0.75, 0.87]$
(\texttt{exact}) and $0.75\,[0.68, 0.81]$ (\texttt{far}), with a more modest
increase for \texttt{close} ($0.66\,[0.58, 0.73]$). We next test directly
whether supervising these upstream tokens drives RLVR's gains
(\S\ref{sec:pref-interv}).

\subsection{Upstream-Token Supervision Matters Disproportionately}
\label{sec:pref-interv}

\begin{table*}[t]
    \centering
    \footnotesize
    \setlength{\tabcolsep}{1pt}
    \begin{tabular}{l|rrr}
        \toprule
        \textbf{Checkpoint}    & \textbf{AIME25} (30) & \textbf{AIME26} (30) & \textbf{MATH500} (410) \\
        \midrule
        \texttt{Distilled}     & $\mathbf{5.00}\,[1.67, 8.75]$   & $\mathbf{5.42}\,[0.00, 12.08]$   & $\mathbf{54.97}\,[51.83, 58.08]$ \\
        \texttt{Exact}         & $\mathbf{20.00}\,[8.75, 32.92]$ & $\mathbf{16.25}\,[7.08, 26.67]$  & $\mathbf{85.88}\,[83.14, 88.51]$ \\
        SM                     & $\mathbf{18.33}\,[6.67, 31.67]$ & $\mathbf{21.67}\,[10.42, 35.00]$ & $\mathbf{86.01}\,[83.11, 88.81]$ \\
        \textbf{PM}            & $\mathbf{0.83}\,[0.00, 2.08]$   & $\mathbf{2.50}\,[0.00, 7.08]$    & $\mathbf{65.24}\,[61.25, 69.24]$ \\
        \midrule
        $\Delta$SM             & $\mathbf{-1.67}\,[-4.58, +1.25]\,(p{=}0.33)$   & $\mathbf{+5.42}\,[+1.25, +10.83]\,(p{=}0.03)$  & $\mathbf{+0.12}\,[-1.28, +1.52]\,(p{=}0.88)$ \\
        $\Delta$PM             & $\mathbf{-19.17}\,[-31.67, -8.75]\,(p{<}0.01)$ & $\mathbf{-13.75}\,[-24.17, -5.42]\,(p{<}0.01)$ & $\mathbf{-20.64}\,[-23.63, -17.68]\,(p{<}0.01)$ \\
        \bottomrule
    \end{tabular}
    \caption{
        \textbf{Performance with masked training.} We perform RLVR training with
        gradient updates masked on $25\%$ of completion tokens, either from the
        prefix (\texttt{Prefix Masked}, PM) or the suffix (\texttt{Suffix
        Masked}, SM). We report \passk{1}-accuracy (\%, $\mathrm{avg}@8$) with
        question-level 95\% bootstrap CIs, alongside paired bootstrap
        differences ($\Delta$, two-sided $p$-values) relative to RLVR (Exact).
    }
    \label{tab:masking}
\end{table*}

To test \textbf{RQ3}, we intervene directly on where policy gradients are
applied: \textbf{if reinforcing upstream reasoning drives RLVR's gains,
withholding gradients from the prefix should be far more detrimental than
withholding them from an equal fraction of the suffix}. We RL-train two
additional checkpoints from \texttt{distilled} with exact rewards, masking the
policy loss on either the first $25\%$ (\texttt{Prefix Masked}) or the final
$25\%$ (\texttt{Suffix Masked}) of each trajectory. Both models generate and are
verified on complete trajectories; only the token positions contributing to the
policy loss are masked.

\paragraph{Withholding prefix-token supervision severely impairs accuracy.}
Table~\ref{tab:masking} reveals a stark positional asymmetry.
\texttt{Suffix Masked} matches \texttt{exact} on MATH500 ($86.01\%$ vs.\
$85.88\%$, $p=0.88$) and AIME25 ($p=0.33$), and reaches $21.67\%$ on AIME26
($+5.42$pp, $p=0.03$), demonstrating that RLVR's gains persist even when the
final quarter of the trace (including the final answer) receives no direct
gradient. In contrast, \texttt{Prefix Masked} drops to $65.24\%$ on MATH500
($-20.64$pp vs.\ \texttt{exact}, $p<0.0001$), erasing two-thirds of RLVR's gain,
and collapses below \texttt{distilled} on both AIME25 ($0.83\%$ vs.\ $5.00\%$)
and AIME26 ($2.50\%$ vs.\ $5.42\%$).

Crucially, \texttt{Prefix Masked} exhibits training instability
(Fig.~\ref{fig:training-curves}), whereas all four other runs (\texttt{exact},
\texttt{close}, \texttt{far}, and \texttt{Suffix Masked}) train smoothly under
the identical $\beta=0$ objective, hyperparameters, and format reward---even
under substantial reward relaxation or an equal $25\%$ suffix mask. Among our
five training conditions, instability emerges only when upstream-token
supervision is withheld.

\begin{figure}[t!]
    \centering
    \includegraphics[width=\linewidth]{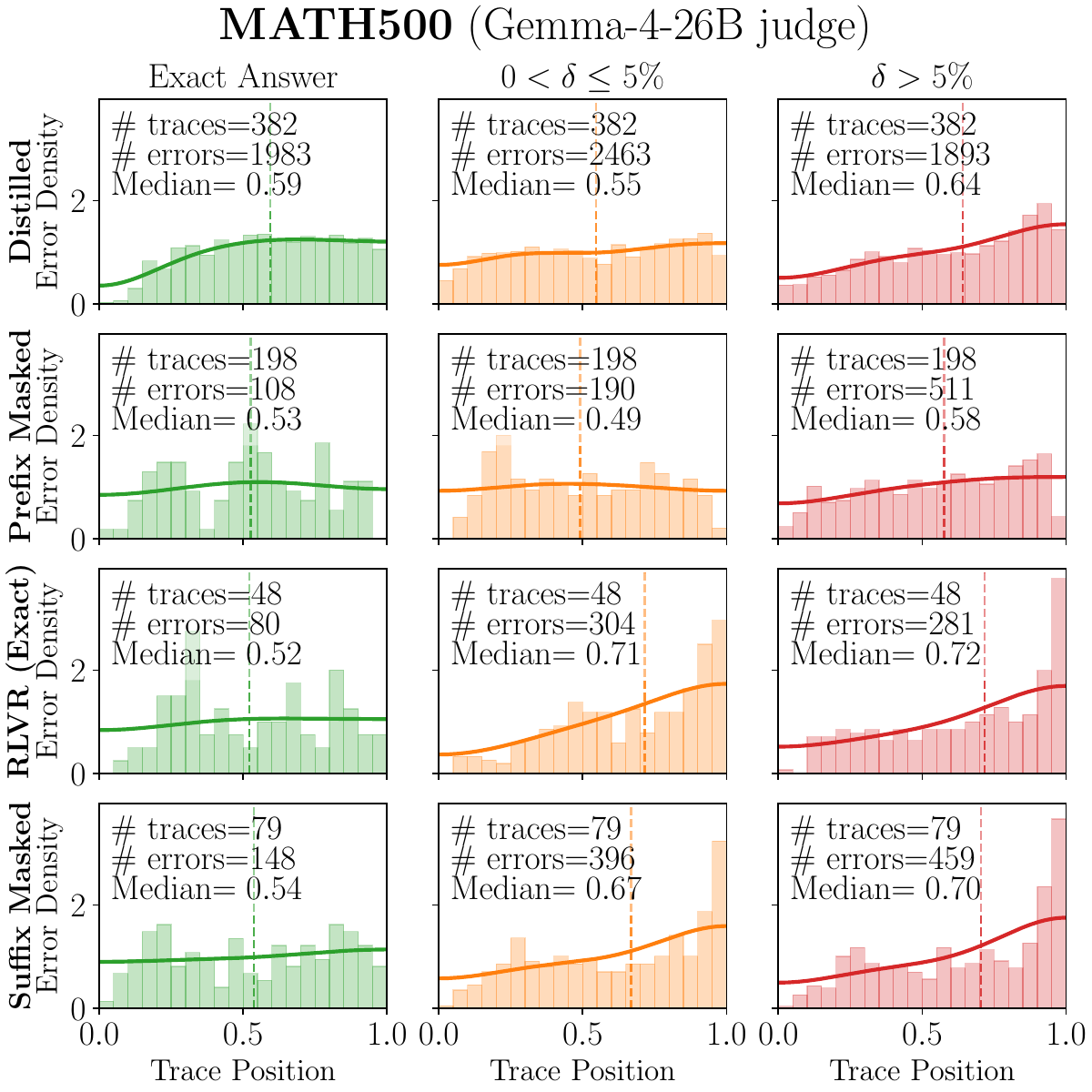}
    \caption{
        \textbf{How masking affects error locations.} Late-error concentration
        persists under \texttt{Suffix Masked} but disappears under
        \texttt{Prefix Masked} (similar pattern observed under on-policy
        sampling on AIME in Fig.~\ref{fig:natural-error-density}).
    }
    \label{fig:prefix-error-density}
\end{figure}

\paragraph{Prefix masking disrupts local validity and error structure.}
Repeating the \textsc{exact}-trace analysis of \S\ref{sec:trace-validity} on
MATH500, \texttt{Suffix Masked} matches \texttt{exact}'s validity gain over
\texttt{distilled} ($+9.4$pp $[6.8, 13.4]$ vs.\ $+9.4$pp $[4.2, 15.7]$), whereas
\texttt{Prefix Masked} achieves only $+5.6$pp $[3.8, 7.6]$. Likewise, the
late-error concentration observed under \texttt{exact} is preserved under
\texttt{Suffix Masked} but disappears under \texttt{Prefix Masked}
(Fig.~\ref{fig:prefix-error-density}), demonstrating a similar pattern under
unconditional on-policy sampling on the $60$ AIME2025/26 problems
(Appendix~\ref{sec:appendix-extra}, Fig.~\ref{fig:natural-error-density}).

Taken together, these interventions establish a pronounced asymmetry between
\emph{where RLVR evaluates a trajectory} and \emph{where direct policy
supervision matters most}. Because upstream tokens jointly encode problem
formulation, strategy selection, local mathematical steps, and downstream
progression, positional masking does not isolate a single mediating mechanism.
To understand what specifically breaks when prefix-token supervision is removed,
we next inspect the \texttt{Prefix Masked} traces.

\section{Local Validity Does Not Guarantee Reasoning Progress}
\label{sec:discussion}

A natural assumption in step-level reasoning evaluation is that fewer local
errors should translate into higher accuracy. Inspecting \texttt{Prefix Masked}
on AIME25 and AIME26 provides a compelling counterexample. Because its near-zero
accuracy precludes an \textsc{exact}-trace validity comparison
(\S\ref{sec:trace-validity}), we instead measure the unconditional probability
of an error-free $25\%$ prefix on AIME ($3$ rollouts per question, $N=180$).
Surprisingly, \texttt{Prefix Masked} achieves an error-free prefix rate of
$0.91\,[0.87, 0.95]$---exceeding \texttt{exact} ($0.81\,[0.75, 0.87]$),
\texttt{Suffix Masked} ($0.75\,[0.68, 0.81]$), and every other checkpoint
despite solving almost no problems (Table~\ref{tab:masking}).

Further analysis of these traces resolves the paradox (Table~\ref{tab:stalling}):
\texttt{Prefix Masked} avoids local errors by \emph{stalling} rather than
advancing the derivation. Although $98.3\%$ of its AIME traces emit a
\verb|\boxed{}| environment (matching \texttt{exact} at $96.7\%$, $p=0.46$,
consistent with the unmasked suffix and auxiliary format reward), only $47.8\%$
contain a valid integer answer, compared to $98.9\%$ for \texttt{exact}
($\Delta = -51.1\text{pp}\,[-58.9, -43.3]$, $p < 0.0001$). Simultaneously, trace
repetition spikes sharply: $4$-gram repetition rises from $12.4\%$
(\texttt{exact}) to $49.0\%$ ($\Delta = +36.6\text{pp}\,[+33.0, +40.1]$,
$p<0.0001$), and the mean maximum token-F1 overlap between each step and any
preceding step rises from $42\%$ to $65\%$ ($\Delta = 23\text{pp}\,[20, 26]$,
$p<0.0001$). This also explains the drop in total detected errors under
\texttt{Prefix Masked} in Fig.~\ref{fig:natural-error-density} ($116$ errors
vs.\ $809$--$1{,}339$ for other checkpoints). By contrast,
\texttt{Suffix Masked} shows no statistically significant difference from
\texttt{exact} on valid-answer rate ($98.3\%$, $p=0.78$), $4$-gram repetition
($12.9\%$, $p=0.30$), or step-level F1 ($42\%$, $p=0.78$). The same pattern
appears on MATH500, though less severely: \texttt{Prefix Masked} drops
valid-answer rate by $-16.2\text{pp}$ ($83.5\%$ vs. $99.7\%$ for \texttt{exact})
and raises $4$-gram repetition by $+13.8\text{pp}$ ($24.8\%$ vs.\ $11.0\%$; both
$p < 0.0001$), whereas \texttt{Suffix Masked} stays near \texttt{exact}
($98.9\%$ and $12.6\%$).

Trace inspection confirms this failure mode (Fig.~\ref{fig:prefix-fail}):
\texttt{Prefix Masked} repeatedly restates intermediate objectives, revisits
valid setup steps, or describes calculations without executing them. This
failure mode establishes an important conceptual boundary: \textbf{local
validity and reasoning progress are distinct properties}. A trajectory can
remain locally error-free simply by avoiding substantive mathematical
commitments. On harder, longer-horizon problems like AIME, upstream-token
supervision in RLVR thus appears to matter not only for suppressing local
errors, but also for \emph{advancing} a derivation.
\begin{table}
    \centering
    \footnotesize{
    \setlength{\tabcolsep}{3.5pt}
    \begin{tabular}[c]{l|c c c|c c c}
        \toprule
        \textbf{Metric}                 & \multicolumn{3}{c|}{\textbf{AIME2025/26}}  & \multicolumn{3}{c}{\textbf{MATH500}}          \\
        \midrule
                                        & \texttt{exact} & \texttt{PM} & \texttt{SM} & \texttt{exact} & \texttt{PM} & \texttt{SM} \\
        \midrule
        Has \verb|\boxed{}|             & 96.7 & 98.3   & 96.1                                       & 99.7 & 98.6   & 99.4      \\
        Valid Answer                    & 98.9 & 47.8   & 98.3                                       & 99.7 & 83.5   & 98.9      \\
        4-gram rep.                     & 12.4 & 49.0   & 12.9                                       & 11.0 & 24.8   & 12.6      \\
        Max prev. F1                    & 42   & 65     & 42                                         & 42   & 52     & 42        \\
        \bottomrule
    \end{tabular}}
    \caption{
        \textbf{Local error avoidance without progress.}
        \texttt{Prefix Masked} (\texttt{PM}) achieves the highest error-free
        prefix rate on AIME while stalling into severe repetition and failing to
        produce valid answers, whereas \texttt{Suffix Masked} (\texttt{SM})
        matches \texttt{exact}.
    }
    \label{tab:stalling}
\end{table}

\section{Conclusions}
\label{sec:conclusion}

How does final-answer feedback improve preceding reasoning? Across our three
research questions, our findings reveal a sharp asymmetry between \emph{where
RLVR evaluates a trajectory} and \emph{where direct policy supervision matters
most}. Although RLVR scores only the final outcome, neither precise
discrimination between exact answers and near misses (\textbf{RQ1}) nor direct
policy gradients on the final quarter of a rollout (\textbf{RQ3}) is necessary
to preserve its exact-answer accuracy gains. Withholding prefix-token
supervision from the first quarter, by contrast, removes two-thirds of the
MATH500 gain and drives AIME accuracy below the \texttt{distilled} initialization.

These effects extend to the reasoning traces themselves (\textbf{RQ2}). RLVR
improves local step validity even among \textsc{exact} trajectories, increases
error-free prefix rates, and concentrates remaining non-terminal errors in
incorrect traces toward the end of the rollout. Relaxed verification and suffix
masking retain both patterns, whereas prefix masking attenuates the
local-validity gain on MATH500 and disrupts late-error concentration.

While this picture aligns with the upstream-reasoning view in
Fig.~\ref{fig:diagram}, inspecting the \texttt{Prefix Masked} failure mode
uncovers an essential qualification: \textbf{local validity alone does not
guarantee reasoning progress}. Without prefix-token supervision, the policy
maintains highly error-free prefixes by stalling, i.e., restating objectives and
revisiting valid setup steps without executing calculations. This distinction
between \emph{local validity} and \emph{reasoning progress} shows that
step-level error avoidance alone cannot account for RLVR's gains, raising an
open question: how does outcome-based supervision teach models not only which
steps are valid, but also which are worth taking?

\section*{Limitations}
\label{sec:limit}

\paragraph{Model scale and computational budget.} Our experiments comprise five
RLVR training conditions initialized from a common distilled
\texttt{Qwen3-8B-Base} checkpoint. Each run requires approximately $400$ H100
GPU-hours, amounting to $\sim$2,000 GPU-hours for RLVR training alone. Given
this computational budget, we prioritized complementary interventions over
repeated training runs. Consequently, our question-level bootstrap confidence
intervals quantify evaluation uncertainty conditional on the trained checkpoints,
rather than variability across training seeds. Whether the magnitude of the
observed asymmetry and the prefix-masked instability persist across independent
runs, model families, and scales remains open.

\paragraph{Scope of the intervention.} Our masking experiments establish a
positional asymmetry in the effectiveness of direct policy supervision in our
setting. However, early tokens jointly encode problem formulation, strategy
selection, and intermediate mathematical reasoning. Masking these tokens does
not distinguish their individual contributions. Likewise, the robustness of
RLVR to relaxed verification is consistent with the shared-prefix hypothesis in
Fig.~\ref{fig:diagram}, but does not establish it uniquely.

\paragraph{Measuring reasoning quality.} Our step-level analyses rely on an
automated judge. Although the judge achieves $89.9\%$ F1 on \texttt{ProcessBench}
(MATH) and our error-localization trends replicate under an independent judge,
automated judgments remain an imperfect proxy for mathematical correctness.
Moreover, local validity measures error avoidance, not reasoning progress. As
demonstrated in \S\ref{sec:discussion}, a model can satisfy the former without
achieving the latter. Error locations may also reflect where substantive
mathematical operations occur within a trajectory.

\paragraph{Domain and numerical-answer scope.} We study mathematical reasoning
tasks with numerical answers, restricting our relative-error analyses to non-zero
real-valued targets. Numerical proximity need not imply similarity in reasoning,
and the relationship between intermediate validity and outcome rewards may
differ in domains such as code generation and agentic planning. Whether the
observed positional asymmetry extends to these settings remains to be established.

\section*{Ethics Statement}

In keeping with ACL ethical guidelines, all scientific artifacts generated for
this study---including code, prompts, and data---are made freely available as
open source under the MIT license. Only public datasets available on the
\href{https://huggingface.co/}{Hugging Face} platform were used in the study.
AI assistants were not used in ideation or implementation, and their usage was
limited to presentation tasks (e.g., condensing, grammar checks).
\emph{We do not foresee any potential ethical, societal, or environmental risks from this work.}

\bibliography{backmatter/references.bib}
\appendix
\section{Training Details}
\label{sec:appendix-expdet}

We start with \texttt{Qwen3-8B-Base} \citep{qwen3} and perform LongCoT
distillation using $50$K randomly sampled examples from the
\href{https://huggingface.co/datasets/open-r1/OpenThoughts-114k-math}{\texttt{OpenThoughts-114k-math}}
dataset to obtain \texttt{distilled}. We apply Q-LoRA \citep{qlora}
($r=64, \alpha=128$) fine-tuning for $1$ epoch ($\text{lr}=5 \times 10^{-4}$)
with \texttt{max\_tokens} $=16$K, a batch size of $64$, a cosine learning rate
scheduler with $5\%$ warm-up, and the \texttt{AdamW} optimizer.

All RLVR checkpoints are initialized from \texttt{distilled} and trained on
\texttt{DAPO-math-17k} \citep{yu2026dapo}, which contains $17{\small,}398$
mathematics problems with integer solutions. Training is performed using the
\texttt{GRPOTrainer} from TRL \citep{vonwerra2020trl} with \texttt{vLLM}
\citep{vllm} for rollout generation. We use the Dr.~GRPO objective
\citep{drgrpo} to avoid length-based biases and, following \citet{yu2026dapo},
apply asymmetric clipping ($\epsilon_{\text{low}}=0.2$,
$\epsilon_{\text{high}}=0.28$). Following
\citet{drgrpo, yu2026dapo, hu2025openreasonerzero}, we also set the KL penalty
to $\beta = 0$. We use a group size of $G=8$, sampling temperature $T=1.0$, and
a maximum completion length of $4{\small,}096$ tokens. Models are trained in
\texttt{bfloat16} precision with a learning rate of $1 \times 10^{-6}$,
per-device batch size $4$, and $3$ gradient accumulation steps for $\sim 2.12$
epochs on $4 \times 4$ H100 GPUs, resulting in $2{\small,}000$ total gradient
updates ($\sim 400$ GPU-hours per run).

\begin{figure*}[t]
    \centering
    \includegraphics[width=\textwidth]{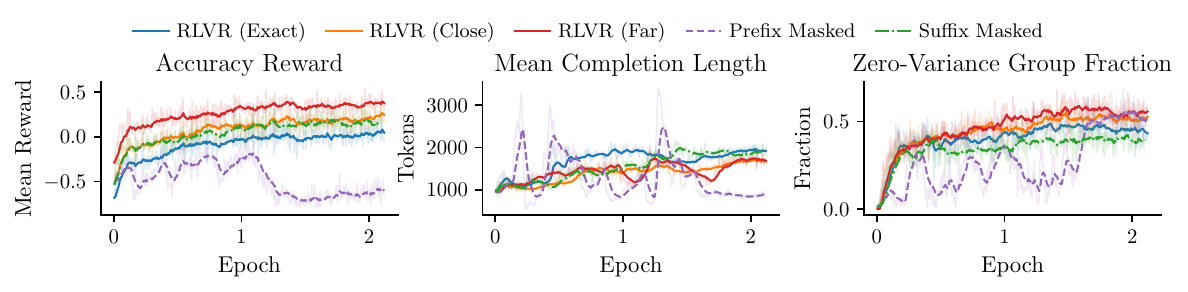}
    \caption{Training statistics for the five RLVR runs.}
    \label{fig:training-curves}
\end{figure*}

Accuracy rewards are computed with the
\href{https://github.com/huggingface/Math-Verify}{Math-Verify} library, paired
with a format reward ($\pm0.5$) that incentivizes including a closing
\texttt{</think>} tag and placing the final answer in a single
\verb|\boxed{...}| expression. For relaxed-reward runs, predictions that fail
exact symbolic verification are numerically evaluated and awarded $+1.0$ if
$|y - \hat{y}| \le \tau$ and $-1.0$ otherwise (\S\ref{sec:training}).
Length-based rewards and entropy bonuses are not employed. The chat templates
for \texttt{distilled} and all RLVR checkpoints are identical and are
distributed alongside the models. For the masked-supervision experiments
(\S\ref{sec:pref-interv}), we modify the internal \texttt{completion\_mask}
immediately before computing the policy gradient: for each rollout $i$ with
$L_i$ active completion tokens, we zero out either the first
$\lfloor 0.25 L_i \rfloor$ tokens (\texttt{Prefix Masked}) or the last
$\lfloor 0.25 L_i \rfloor$ tokens (\texttt{Suffix Masked}). Rollout generation,
answer extraction, and reward computation remain completely unchanged.

\section{LLM-as-a-Judge}
\label{sec:appendix-judge}

\begin{table*}
    \centering
    \begin{tabular}[c]{p{24em} r r r}
        \toprule
        \multirow{2}{*}{Model}                                          & \multicolumn{3}{c}{\textbf{ProcessBench (MATH)}} \\ 
                                                                        & Err. (\%)      & Corr. (\%)     & F1 (\%)   \\ 
        \midrule
        \texttt{gemma-4-26B-A4B}$^*$ \citep{gemma4}                     & \textbf{85.2}  & \textbf{95.1}  & \textbf{89.9}  \\
        \texttt{Qwen3.8-27B}$^*$ \citep{qwen381, qwen382}               & 84.5           & 91.6           & 87.9  \\
        \texttt{o1-mini}$^{*\dagger}$ \citep{openai2024o1card}          & 83.5           & \textbf{95.1}  & 88.9  \\
        \texttt{QwQ-32B-Preview}$^{*\dagger}$ \citep{qwq32b}            & 78.1           & 79.3           & 78.7  \\
        \texttt{GPRM-14B-GRPO}$^{\dagger}$ \citep{Zhang20262611}        & 72.2           & 88.0           & 79.3  \\
        \texttt{GPRM-4B-GRPO}$^{\dagger}$ \citep{Zhang20262611}         & 70.0           & 86.8           & 77.5  \\
        \texttt{GenPRM-7B}$^{\dagger}$ \citep{zhao2025genprms}          & 70.7           & 86.6           & 77.9  \\
        \texttt{R-PRM-7B-DPO}$^{\dagger}$ \citep{she2025rprm}           & 71.2           & 83.5           & 76.9  \\
        \bottomrule
    \end{tabular}
    \caption{
        \textbf{Performance comparison of various step judges.}
        The models marked with $*$ are prompted critics, others are PRMs.
        The performance metrics of models marked with $\dagger$ are taken from
        the work by \citet{Zhang20262611}.
    }
    \label{tab:judge-val}
\end{table*}

\begin{figure*}
    \begin{center}
    \begin{subfigure}{.48\textwidth}
        \begin{center}
            \includegraphics[width=\linewidth]{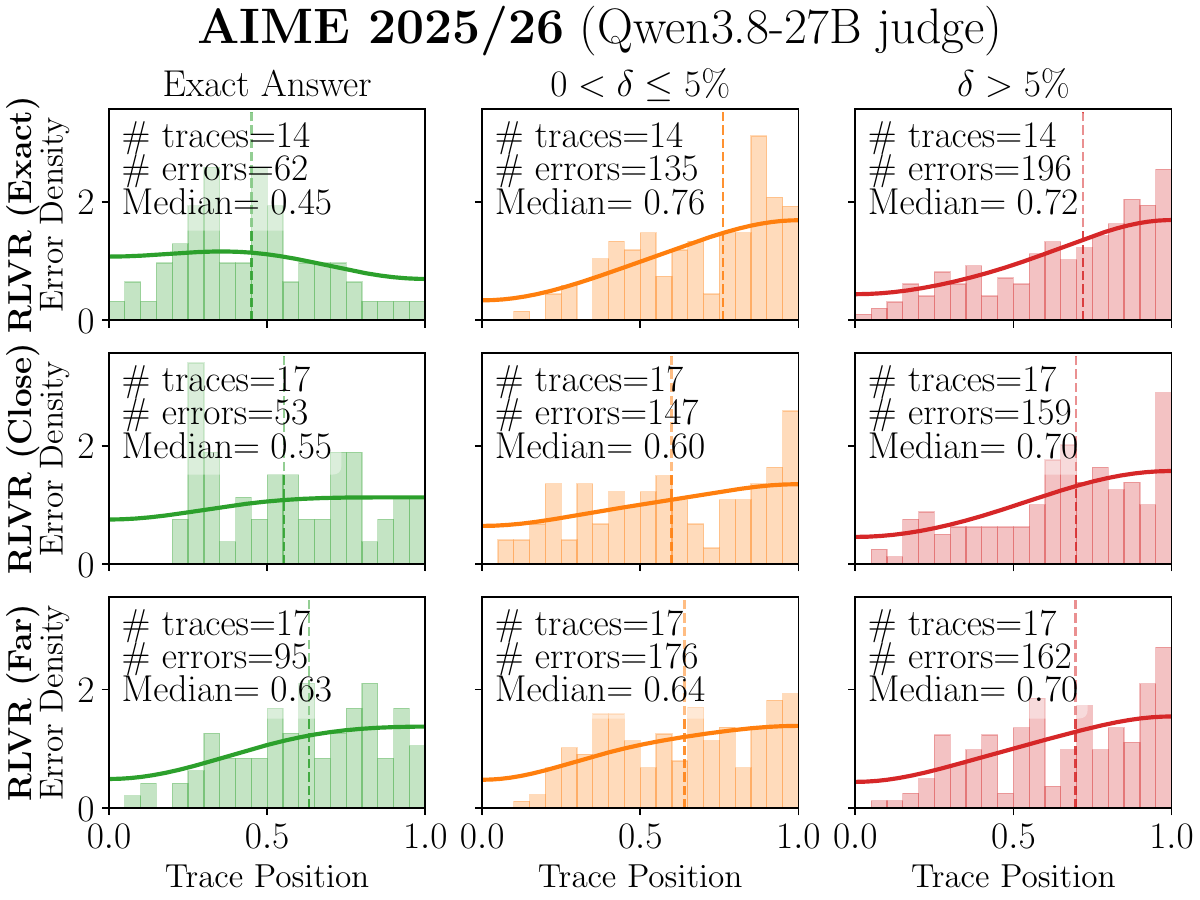}
        \end{center}
    \end{subfigure}
    \begin{subfigure}{.48\textwidth}
        \begin{center}
            \includegraphics[width=\linewidth]{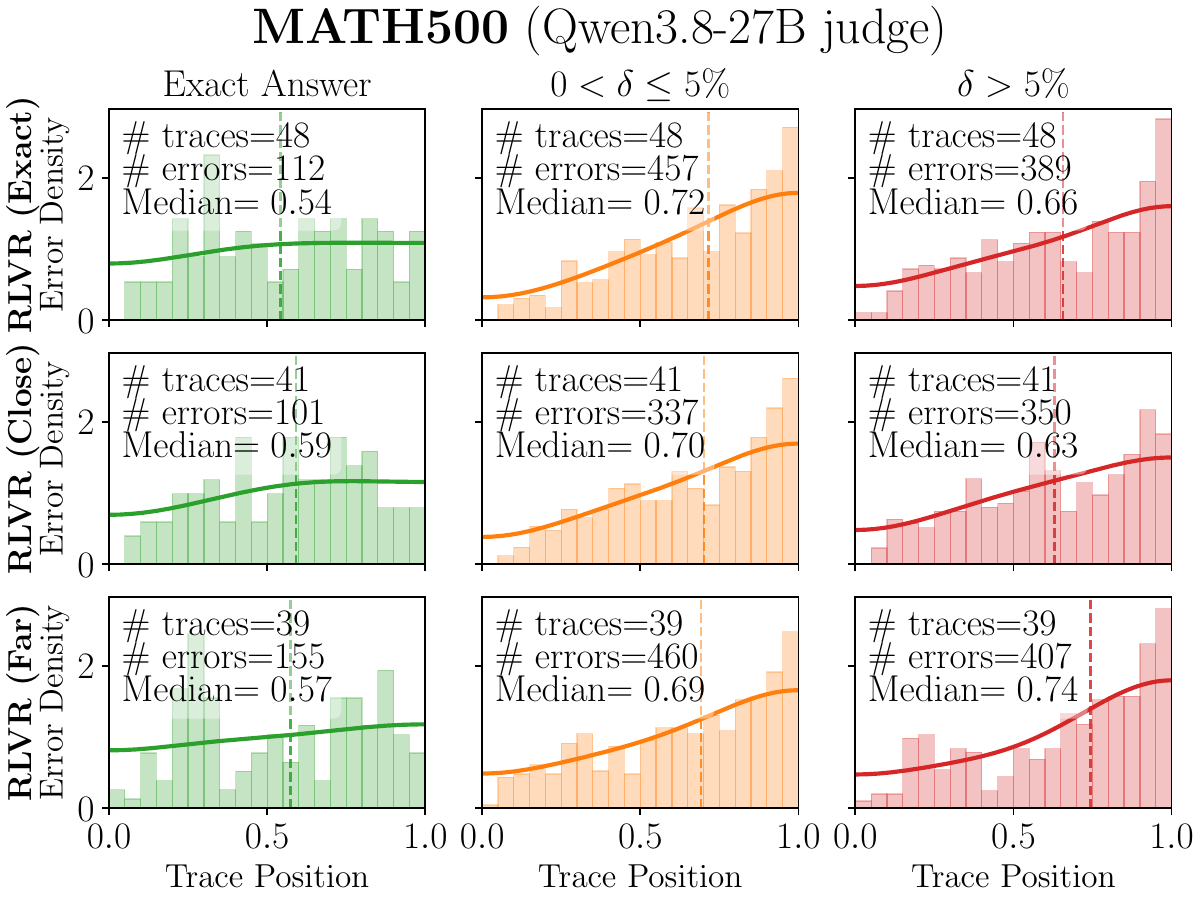}
        \end{center}
    \end{subfigure}
    \end{center}
    \caption{
        \textbf{Ablation with an alternate LLM (\texttt{Qwen3.8-27B}) as a judge.}
        Our localization results (\S\ref{sec:localizing}) are robust to the
        choice of a judge.
    }
    \label{fig:error-density3}
\end{figure*}

Evaluating local reasoning validity across chain-of-thought traces requires a
step-level verifier that is sensitive to subtle algebraic or logical errors,
conservative against false positives on benign exploratory text, and
computationally tractable across tens of thousands of steps. We selected
\texttt{gemma-4-26B-A4B} as a zero-shot prompted critic based on validation
results on the MATH split of ProcessBench \citep{processbench} (1K problems
with step-level correctness annotations across diverse model traces). As shown
in Table~\ref{tab:judge-val}, our zero-shot \texttt{gemma-4-26B-A4B}
\citep{gemma4} critic achieves an F1 of \textbf{89.9\%}, outperforming both
dedicated PRMs and the other prompted critics evaluated. As shown in
Fig.~\ref{fig:judge_prompt}, the model is prompted with the problem statement,
the ground-truth answer, all preceding steps, and the target step. We also ran
an ablation replacing \texttt{gemma-4-26B-A4B} with \texttt{Qwen3.8-27B}
\citep{qwen381, qwen382} (Fig.~\ref{fig:error-density3}) and found that our
conclusions remain unchanged.

Before judging, we sample rollouts in two ways: (i) \textbf{natural}, wherein a
fixed number of traces are randomly selected without replacement, or (ii)
\textbf{stratified}, wherein one \textsc{exact}, one \textsc{near-miss}, and
one \textsc{far} trace are randomly selected per question. The \textbf{natural}
selection strategy preserves the on-policy distribution and is therefore suited
to estimating policy-level properties such as the error-free prefix probability
in \S\ref{sec:localizing}. The \textbf{stratified} selection strategy isolates
differences across trajectory types; notably, only questions with at least one
\textsc{exact}, one \textsc{near-miss}, and one \textsc{far} rollout are
retained for our analysis. Each sampled response is partitioned into contiguous,
character-indexed steps by a deterministic regex-based segmenter. The segmenter
prevents breaks at code blocks and inline and display \LaTeX{} math environments.

We serve \texttt{gemma-4-26B-A4B} using \texttt{vLLM} \citep{vllm} with tensor
parallelism of 4, $T=0.6$, $\text{top\_p}=0.95$, and $\text{max\_tokens}=4096$.
Since the prompt (Fig.~\ref{fig:judge_prompt}) places the system instruction,
problem statement, reference answer, and previous steps at the beginning, the
automatic prefix caching feature of \texttt{vLLM} reuses the KV cache across
consecutive steps of the same trace, substantially reducing compute overhead.
For each step, we sample $n=3$ independent rationales and arrive at a final
judgment via majority voting. There were no final judgment extraction errors
with \texttt{gemma-4-26B-A4B}, and they were $<1\%$ with \texttt{Qwen3.8-27B}.

For every step judged incorrect, we record its \textbf{normalized trace
position} as the character-level midpoint $p_j = \frac{a_j + b_j}{2L}$, where
$L$ is the ending character offset of the final segment, and $a_j, b_j$ are the
character offsets of step $j$. Because \textsc{near-miss} and \textsc{far}
traces necessarily emit an incorrect final answer in their terminal step, this
trivial final-step error is excluded from all trace-validity and spatial-density
analyses.

\begin{figure*}[t]
    \centering
    \begin{tcolorbox}[colback=boxcol,colframe=black]
        \footnotesize{
            \textbf{[System]}\\[2pt]
            \# Identity\\
            You are a strict mathematical reasoning verifier. You will be given a math
            problem, its known ground-truth final answer, a prefix of previous solution
            steps, and the CURRENT STEP to evaluate.\\
            Your job is to determine whether the CURRENT STEP contains a concrete
            mathematical, algebraic, or logical error (e.g., wrong calculation, invalid
            inference, misapplied theorem, dropped sign/factor, false claim, or
            unjustified guess of a numerical answer).\\
            \# Instruction\\
            * Mark CORRECT if the step is mathematically valid, OR if it is benign meta-commentary, restating the problem, planning, section headers, or harmless meandering/backtracking without a false mathematical claim.\\
            * Mark INCORRECT only if the step introduces an actual error in reasoning, computation, or conclusion.\\
            * Evaluate ONLY the CURRENT STEP given the preceding context; do not flag errors that already happened in earlier steps unless this step repeats or commits a new error.\\[4pt]
            Respond with a brief explanation, followed on the final line by exactly one of:\\
            \texttt{VERDICT: CORRECT}\\
            \texttt{VERDICT: INCORRECT}\\
            \textbf{[User (Example from MATH500)]}\\[2pt]
            \# Problem\\[2pt]
            An equiangular octagon has four sides of length $1$ and four sides of length $\frac{\sqrt{2}}{2}$, arranged so that no two consecutive sides have the same length. What is the area of the octagon?\\[4pt]
            \# Reference Final Answer\\[2pt]
            $\frac{7}{2}$\\
            \texttt{\_\_\_}\\
            \# Previous Steps\\[2pt]
            To tackle this problem, I'll start by understanding what an equiangular octagon is.\\
            From what I recall, an equiangular polygon is one where all interior angles are equal.\\
            For an octagon, that would mean each interior angle is 135 degrees since the formula for the interior angle of a regular polygon is $(n-2)\times 180/n$, and for $n=8$, that's $(6\times 180)/8 = 135$ degrees.\\
            Given that the octagon is equiangular but not necessarily regular (since the side lengths alternate), I need to figure out how to arrange the sides of lengths $1$ and $\sqrt{2}/2$ such that no two consecutive sides are the same.\\
            \textit{[\dots]}\\[3pt]
            3. Turn 45 degrees and move $\sqrt{2}/2$ units.\\[2pt]
            \texttt{\_\_\_}\\
            \texttt{\# Current Step to Evaluate}\\[2pt]
            The direction is now 45 degrees, so the change in coordinates is $(\sqrt{2}/2 \cdot \cos(45^\circ), \sqrt{2}/2 \cdot \sin(45^\circ)) = (\sqrt{2}/2 \cdot (\sqrt{2}/2), \sqrt{2}/2 \cdot (\sqrt{2}/2)) = (1/2, 1/2)$.
        }
    \end{tcolorbox}
    \caption{\textbf{System prompt and example input for the LLM judge.}}
    \label{fig:judge_prompt}
\end{figure*}

\section{Additional Results}
\label{sec:appendix-extra}

This section contains supporting details pertinent to the paper.

\begin{table}[htbp]
    \centering
    \footnotesize{\begin{tabular}{l|ccc}
        \toprule
        Checkpoint      & \multicolumn{3}{c}{$\Delta$ (\textsc{near-miss} $-$ \textsc{exact})}\\
                        & $\Delta$      & $95\%$ CIs        & $p$-value \\
        \midrule
                        & \multicolumn{3}{c}{\textbf{MATH500}}          \\
        \midrule
        RLVR (Exact)    & $+0.14$       & $[+0.05, +0.23]$  & $p=0.001$ \\
        RLVR (Close)    & $+0.14$       & $[+0.05, +0.24]$  & $p=0.003$ \\ 
        RLVR (Far)      & $+0.08$       & $[-0.03, +0.19]$  & $p=0.076$ \\
        \midrule
                        & \multicolumn{3}{c}{\textbf{AIME}}             \\
        \midrule
        RLVR (Exact)    & $+0.19$       & $[+0.07, +0.30]$  & $p=0.001$ \\
        RLVR (Close)    & $+0.23$       & $[+0.01, +0.43]$  & $p=0.010$ \\
        RLVR (Far)      & $+0.20$       & $[+0.10, +0.31]$  & $p<0.001$ \\
        \bottomrule
    \end{tabular}}
    \caption{
        \textbf{Mean error positions differ between \textsc{near-miss} and
        \textsc{exact} traces under RLVR.} We report paired bootstrapped
        difference between \textsc{near-miss} and \textsc{exact} traces.
    }
\label{tab:err-later}
\end{table}

\begin{figure*}[t]
    \centering
    \includegraphics[width=0.8\textwidth]{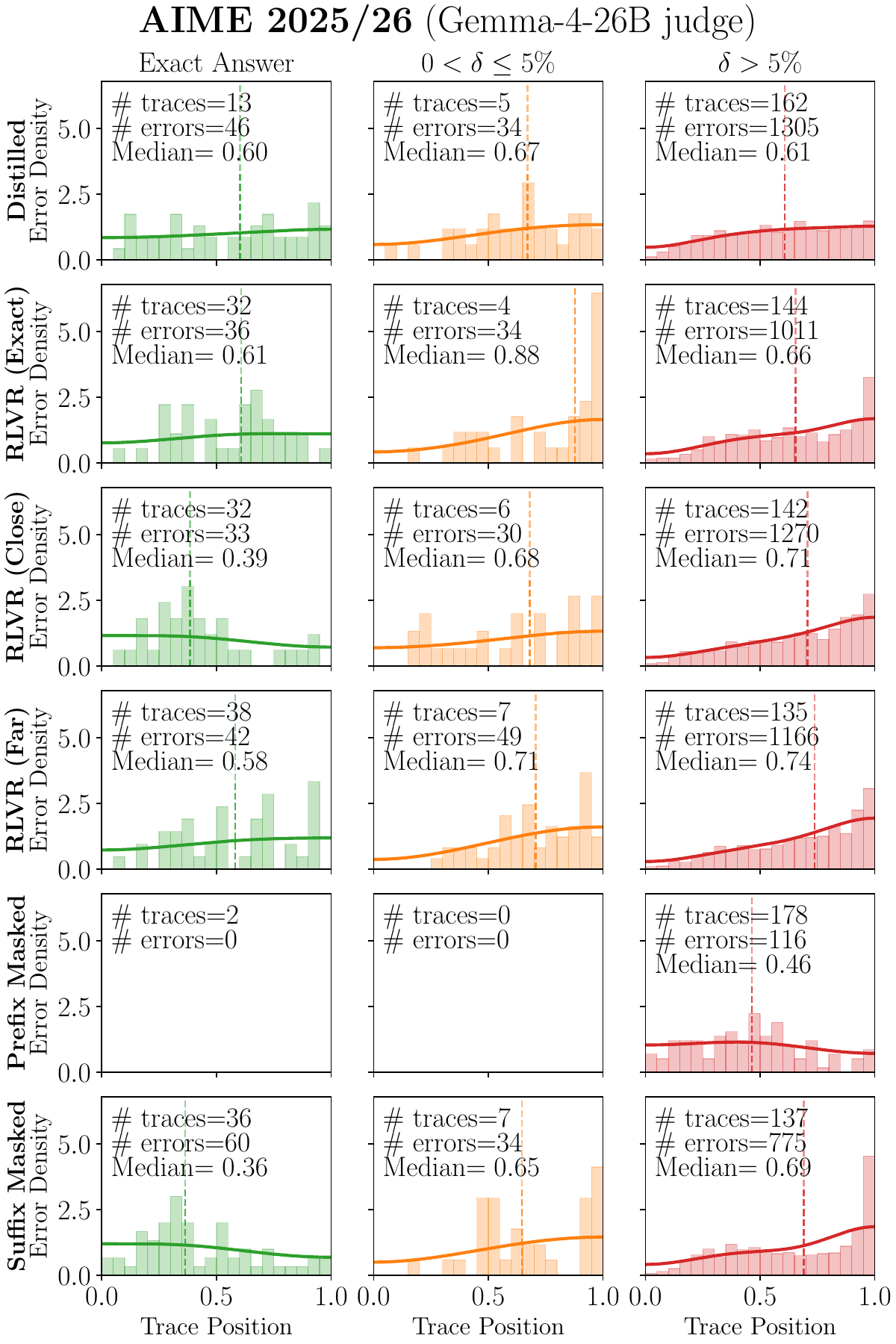}
    \caption{
        \textbf{Spatial error density under unconditional natural sampling on AIME2025/26.}
        Each row evaluates the exact same $60$ problems ($3$ on-policy rollouts
        per question, $N=180$ per checkpoint) with \texttt{gemma-4-26B-A4B},
        removing cross-checkpoint question-subset differences; unparseable
        traces are grouped with $\delta > 5\%$ in the right column. In
        \texttt{exact}, \texttt{close}, \texttt{far}, and \texttt{Suffix Masked},
        non-terminal errors in incorrect traces (\textsc{near-miss} and
        \textsc{far}) concentrate toward the end of the trajectory, whereas
        \texttt{distilled} remains relatively flatter. By contrast,
        \texttt{Prefix Masked} produces no near-misses ($0$ traces in
        $0 < \delta \le 5\%$), loses late-error concentration (median $0.46$
        across $178$ incorrect traces), and exhibits a sharp drop in total
        detected errors ($116$ vs.\ $809$--$1{,}339$ for all other checkpoints),
        reflecting its repetitive stalling behavior (\S\ref{sec:discussion}).
    }
    \label{fig:natural-error-density}
\end{figure*}

\begin{figure*}
    \begin{center}
    \begin{subfigure}{.48\textwidth}
    \begin{tcolorbox}[colback=boxcol,colframe=black, equal height group=pairA]
        \footnotesize{
            \textbf{Question:} Find the sum of all integer bases $b>9$ for which
            $17_b$ is a divisor of $97_b.$
            \tcbline
            \textbf{Response} Step 1:  We need to understand what $17_b$ and
            $97_b$ mean. We know that $17_b$ means $1 \cdot b + 7$ in base $b$,
            and $97_b$ means $9 \cdot b + 7$ in base $b$.\\
            Step 2: We need to find the values of $b$ for which $17_b$ divides
            $97_b$. We need to find the values of $b$ such that $9b + 7$ is
            divisible by $b + 7$.\\
            Step 3: We need to find the values of $b$ for which
            $\frac{9b + 7}{b + 7}$ is an integer. We need to find the values of
            $b$ for which this fraction is an integer.\\
            Step 4:  We need to find a way to simplify the fraction
            $\frac{9b + 7}{b + 7}$. We can try to find a way to express this
            fraction in a simpler form. We can try to find a common factor or
            use polynomial division.\\
            Step 5:  We can try to find the remainder when we divide $9b + 7$ by
            $b + 7$. We need to find the quotient and the remainder of this
            division.\\
            Step 6:  We can use polynomial division to find the quotient and the
            remainder. We need to find how many times $b + 7$ goes into
            $9b + 7$.\\
            Step 7:  We find that $9b + 7 = 9(b + 7) - 56$. We need to find the
            values of $b$ for which $-56$ is divisible by $b + 7$.\\
            Step 8:  We need to find the values of $b$ such that $b + 7$ is a
            divisor of $-56$. We need to find the divisors of $-56$ and then
            find the values of $b$.\\
            Step 9:  We need to find the divisors of $-56$. We find that the
            divisors of $-56$ are $\pm1, \pm2, \pm4, \pm7, \pm8, \pm14, \pm28,
            \pm56$.\\
            Step 10: We need to find the values of $b$ such that $b + 7$ is one
            of these divisors. We need to find the values of $b$ for which
            $b + 7$ is a divisor of $-56$.\\
            Step 11:  We need to find the values of $b$ for which $b + 7$ is a
            divisor of $-56$ and $b > 9$. We need to find the values of $b$ that
            satisfy this condition.\\
            Step 12:  We need to find the values of $b$ for which $b + 7$ is a
            divisor of $-56$ and $b > 9$. We need to find the values of $b$ that
            we get from this condition.\\
            Step 13: We find that we need to find the values of $b$ for which
            $b + 7$ is a divisor of $-56$ and $b > 9$. We need to find the
            values of $b$ that we get from this condition. We will proceed to
            find these values.\\
            We have not yet found the specific values of $b$, but we have
            outlined the steps we need to take. We will continue to find the
            values of $b$ that satisfy the given condition.
        }
    \end{tcolorbox}
    \end{subfigure}
    \begin{subfigure}{.48\textwidth}
    \begin{tcolorbox}[colback=boxcol,colframe=black, equal height group=pairA]
        \footnotesize{
            \textbf{Question:} In $\triangle ABC$ points $D$ and $E$ lie on
            $\overline{AB}$ so that $AD < AE < AB$, while points $F$ and $G$ lie
            on $\overline{AC}$ so that $AF < AG < AC$. Suppose
            $AD = 4$, $DE = 16$, $EB = 8$, $AF = 13$, $FG = 52$, and $GC = 26$.
            Let $M$ be the reflection of $D$ through $F$, and let $N$ be the
            reflection of $G$ through $E$. The area of quadrilateral $DEGF$ is
            $288$. Find the area of heptagon $AFNBCEM$.
            \tcbline
            \textbf{Response} Step 1:  We need to find the lengths of the sides
            of the triangle and the positions of the points $D$, $E$, $F$, and
            $G$. We are given $AD = 4$, $DE = 16$, $EB = 8$, $AF = 13$,
            $FG = 52$, and $GC = 26$. We need to find the lengths of $AB$ and
            $AC$.\\
            Step 2: We can find the length of $AB$ by adding $AD$, $DE$, and
            $EB$: $AB = AD + DE + EB = 4 + 16 + 8 = 38$.\\
            Step 3: We can find the length of $AC$ by adding $AF$, $FG$, and
            $GC$: $AC = AF + FG + GC = 13 + 52 + 26 = 91$.\\
            Step 4: We need to find the area of the heptagon $AFNBCEM$. We know
            the area of quadrilateral $DEGF$ is $288$. We need to find the areas
            of the other parts of the heptagon.\\
            Step 5:  We need to find the area of triangle $ABC$. We can use the
            fact that we have the lengths of the sides of the triangle and the
            area of a smaller quadrilateral within it. We need to find the
            height of the triangle from $A$ to $BC$ to find the area of triangle
            $ABC$.\\
            Step 6:  We need to find the coordinates of the points to find the
            area of the heptagon. We can place the triangle in a coordinate
            system, with $A$ at the origin, $B$ on the x-axis, and $C$ somewhere
            in the plane. We need to find the coordinates of $D$, $E$, $F$, and
            $G$.\\
            Step 7:  We need to find the coordinates of $M$ and $N$. We know
            that $M$ is the reflection of $D$ through $F$, and $N$ is the
            reflection of $G$ through $E$. We need to find the coordinates of
            these points.\\
            Step 8: We need to find the area of the heptagon $AFNBCEM$. We need
            to find the areas of the triangles and quadrilaterals that make up
            the heptagon and then sum them up.\\
            Step 9: We need to find the area of triangle $ABC$ and then find the
            areas of the other parts of the heptagon. We need to find the areas
            of triangles $ADF$, $EFG$, $GCB$, and the quadrilateral $DEGF$.\\
            ...
        }
    \end{tcolorbox}
    \end{subfigure}
    \end{center}
    \caption{\textbf{Failure mode of prefix-masked model.} The prefix-masked
    model does not make progress towards the answer.}
    \label{fig:prefix-fail}
\end{figure*}

\end{document}